%% file: main.tex
\documentclass[11pt]{article}
\usepackage[T1]{fontenc}
\usepackage{lmodern}
\usepackage[letterpaper,margin=1in]{geometry}
\usepackage{amsmath,graphicx,booktabs,microtype}
\usepackage[hidelinks]{hyperref}

\title{What Does Another Question Add?\\
Speech Scores, Follow-up Items, and Interview Text\\
at PHQ-9 Thresholds}
\author{Jiaqi Xu \qquad Xianghe Liu \qquad Sun Tao \qquad Siqi Wang}
\date{}
\hypersetup{pdftitle={What Does Another Question Add? Speech Scores, Follow-up Items, and Interview Text at PHQ-9 Thresholds},pdfauthor={Jiaqi Xu, Xianghe Liu, Sun Tao, Siqi Wang}}
\begin{document}
\maketitle
\begin{abstract}
When several people give the same answers on a short questionnaire, what additional information helps recover their full PHQ-9 score category? We examined a published speech score and follow-up questions in a retrospective replay of completed questionnaires from DAM. Among 152 people with identical answers about energy, self-worth and concentration, speech raised the area under the ROC curve (AUC) from 0.50 to 0.60 for a total score of at least 10. In the full test partition (4,195 people), a policy asking up to five questions averaged 4.07 items. Compared with three fixed questions plus speech, it reduced false negatives from 151 to 99 and false positives from 213 to 135. In a post hoc comparison at the same total item budget, a response-independent policy yielded an expected 189 false negatives and 125 false positives. We also tested whether highlighting these three symptoms helped classify Chinese interview transcripts from 1,275 MMPsy respondents. Participant-level cross-validation gave an AUC of 0.8410 for the full-text baseline and 0.8414 after weighting symptom-related passages (paired difference 0.0004, 95\% interval $-0.0019$ to $0.0027$). Follow-up answers helped recover questionnaire thresholds in DAM. In MMPsy, emphasizing language about the same symptoms added little to the full-text model. Both studies used questionnaire totals as their reference.
\end{abstract}

\section{Introduction}
A person can report fatigue, self-criticism and trouble concentrating and still fall on either side of the PHQ-9 threshold of 10. The other six responses determine where the total falls when the answers to these three are fixed. People giving identical answers on a short form receive identical predictions from a model that sees only those answers. An acoustic measurement or one more answer can separate them.

The PHQ-9 asks how often nine symptoms occurred in the previous two weeks~\cite{phq}. Its items and their sum are available together in some public datasets, allowing a short form to be evaluated against the complete questionnaire. This creates a part--whole relationship. Even an item with little ability to predict the remaining eight contributes directly to the reference score. A high AUC for reconstructing the total can therefore coexist with poor discrimination among people who gave exactly the same answers.

Adaptive questioning and symptom-level prediction both have precedents. Colledani and colleagues built adaptive PHQ-9 assessments and found that low energy could serve as the first question in a decision tree~\cite{adaptive}. Bauer and colleagues evaluated how much acoustic features added to symptom scales in routine care~\cite{voice}. Milintsevich and colleagues trained models on interviews to estimate individual depression symptoms~\cite{symptoms}. We ask how much each additional source contributes at a decision boundary. We compare the number of people missed, the number incorrectly placed above a threshold and the number of items requested on the same completed forms. A second study asks whether the symptoms selected from structured data help a model read free-form accounts in another population.

\input{dam}
\input{budget}
\begin{figure}[htbp]
\centering
\includegraphics[width=0.88\linewidth]{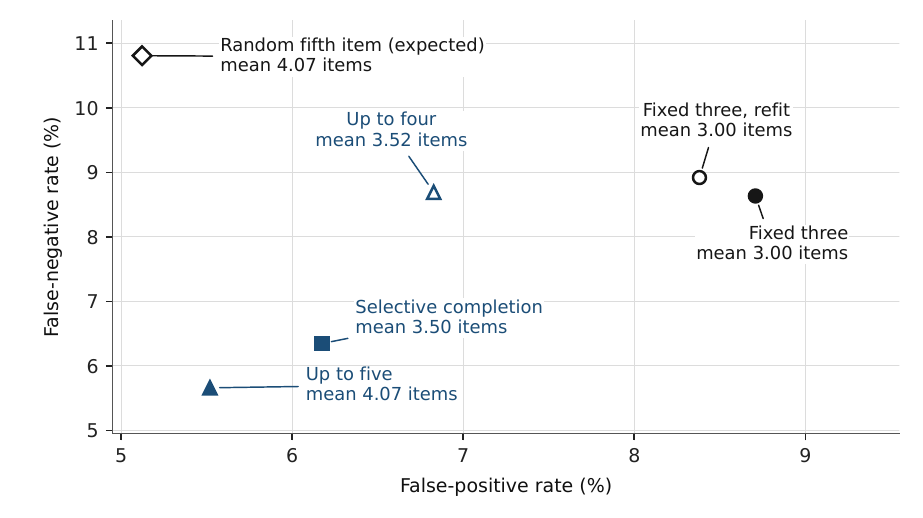}
\caption{Errors at the PHQ-9 threshold of 10 in DAM. The false-negative rate uses the 1,749 participants who reached the threshold. The false-positive rate uses the 2,446 who scored below it. Item counts are means. The response-independent control is shown at its expected rates over random allocation of the fifth question. Selective completion allowed up to nine items.}
\label{fig:errors}
\end{figure}
\input{mmpsy}
\section{Discussion}
The identical-answer group illustrates the distinction between ranking and making a decision. All 152 people started with an observed subtotal of four. Speech raised the chance of ranking a randomly chosen participant above the threshold ahead of one below it to about 60\%. This leaves considerable overlap. A two-dimensional display can show that overlap. In the full replay, reading further answers reduced both kinds of error relative to stopping after three. At the same average burden, concentrating follow-up changed which errors occurred. The preferred policy depends on the relative cost of missing a high total, overestimating a low one and asking another question.

The text experiment asks a different question about the same symptoms. Consider a constructed example. \emph{Small tasks have been leaving me exhausted lately} describes the speaker's recent experience and is relevant to low energy. \emph{My friend has been exhausted lately} has similar vocabulary but a different subject. Even for the first speaker, the sentence does not specify the number of days in the two-week reference period. A passage can be relevant to an item without supplying an item score.

There is a statistical reason why a relevant sentence may add little to a classifier. Let \(Y\) denote a total of at least 10, \(B\) the information retained by the baseline, and \(E\) the extracted symptom evidence. For a given value of \(B\), the odds update is
\[
  \mathrm{odds}(Y=1\mid B,E)=
  \mathrm{odds}(Y=1\mid B)\,
  \frac{p(E\mid Y=1,B)}{p(E\mid Y=0,B)} .
\]
Weighting a passage can recover a detail lost in the mean interview vector. If the baseline already represents that detail, the two conditional evidence distributions may be similar. In MMPsy the three symptom scores alone carried information about the cutoff, yet explicit weighting changed the full model's AUC by less than one thousandth. Finding a relevant sentence gives a reader a place to check the original wording or ask about frequency. Assigning questionnaire points from the mention alone would require evidence we do not have.

Both cohorts constrain the conclusions. DAM's public partitions were used across several rounds of exploration, and the short-form simulation includes only people who completed all nine items. It does not estimate who would finish a shorter interview, what happens when questions are asked in another order, or the time and effort of recording speech. MMPsy supplies Mandarin interviews from a student population, while the DAM speech score comes predominantly from American English recordings about everyday subjects. MMPsy tested the transfer of symptom concepts with a classifier fitted locally. The DAM policy still needs external validation. Neither analysis establishes disorder status by a diagnostic interview, tracks changes within a person, or evaluates a short form's ability to identify self-harm thoughts.

An independent, prospective comparison could assign participants to response-independent or adaptive forms at the same expected item count, retain an independent reference assessment, and measure time and completion as well as errors. For natural-language models, paired transcripts and item-level answers would allow a direct test of what a mention of fatigue predicts about the frequency a person reports.

\section*{Data, analysis materials and tool use}
The analyses use the public DAM validation and test tables and the public MMPsy interview file~\cite{dam,mmpsy}. DAM distributes scores from its speech model in place of audio. MMPsy provides text and total PHQ-9 scores for this analysis. We report aggregates and use a constructed example in the discussion. The supplementary materials identify source versions and provide analysis code and aggregate results. OpenAI Codex assisted with analysis design, implementation, statistical checks, figure preparation, drafting and editing. The BGE model served as the frozen encoder in the MMPsy experiment.

\input{refs}
\end{document}

%% file: dam.tex
\section{How much does one more question tell us?}
\label{sec:dam}

\paragraph{Participants and outcomes.}
The public Kintsugi Depression--Anxiety Model (DAM) release pairs PHQ-9 item responses with a continuous depression score computed from speech~\cite{dam}.
Participants spoke for about one minute about everyday topics, predominantly in American English. The release omits the recordings and excludes recordings with less than 30 seconds of speech. We used the published score, \texttt{scores\_depression}. The PHQ-9 was self- or clinician-administered. We defined two outcomes from its total, $T$: $T\geq5$ and $T\geq10$. Both describe symptom burden on the completed questionnaire. Each question used as input also contributes to $T$.

The official validation and test files contain 8,113 and 7,034 rows respectively. We discarded 96 and 250 rows with missing or placeholder participant IDs, then kept the first row in file order per ID. This yielded 4,896 development participants and 4,195 test participants, with no known IDs in common. All had complete item scores. The test-set counts for scores of 0--4, 5--9, 10--14, 15--19 and 20--27 were 1,188, 1,258, 806, 566 and 377. We replayed each policy on these completed forms, revealing an item only after the policy requested it.

\paragraph{Selecting the starting items.}
Earlier exploration compared all 511 nonempty subsets of the nine items. A subsequent development-set comparison of all 36 pairs and 84 triples asked which fixed forms could distinguish both minimal from mild symptoms and mild from moderate symptoms. We ranked candidates using five-fold predictions stratified by the five PHQ-9 bands, giving the two adjacent-band AUCs equal weight. Q4 (fatigue or low energy) and Q6 (feelings of failure or low self-worth) were selected as the starting pair. Q4, Q6 and Q7 (difficulty concentrating) ranked first among triples with the speech score. The best three-item form using item sums alone on development data was Q2, Q4 and Q7. We used the former triple to study the incremental value of speech and follow-up answers. The official test set and the response pattern studied below were examined in earlier analyses. The later models and thresholds were fixed before their respective evaluations, but none of the DAM comparisons constitutes a fresh external test.

\paragraph{When three answers are identical.}
In the test partition, 152 people gave the same responses to Q4, Q6 and Q7, $(2,1,1)$. Their observed subtotal was four. Reaching $T\geq10$ therefore required at least six points on the other six items. Fifty-seven participants had mild symptoms, 90 had moderate symptoms and five scored 15--19. Any deterministic score based solely on the three answers assigns everyone the same rank (AUC 0.500). Adding speech increased the AUC to 0.600 (paired 95\% interval for the increase by the method of DeLong et al.~\cite{delong}, 0.007 to 0.194). The speech score alone, logistic regression combining speech with the three answers, and a neural network with a two-dimensional bottleneck gave the same ordering within this group. Across all test participants, adding speech to the neural model changed AUC from 0.9714 to 0.9739 and positive-class F1 from 0.9007 to 0.8953. Each model used its own F1-maximizing threshold from the development folds.

\paragraph{Choosing when to ask again.}
For the follow-up experiments, the fixed three-item baseline averaged two sets of logits with equal weights. One network predicted the two thresholds directly. The other estimated the distribution of the unobserved six-item subtotal and combined it with the three observed responses. In five-fold development predictions, we selected one threshold for each outcome by positive-class F1. We then compared policies that retained those decisions when they asked no further questions.

The five-item policy used regularized logistic models for the answers available at each stage. Outside the $(2,1,1)$ group, it prioritized people whose score was closest to either decision threshold in log-odds units. It first asked Q2 (depressed mood) and, if uncertainty remained, Q5 (appetite change). For the identical-answer group it asked Q1 (loss of interest) and stopped. In development we searched the 30 ordered pairs of distinct remaining items for the general branch. We varied routing cutoffs and selected the policy maximizing the smallest relative reduction in the four error counts, subject to a mean budget of at most 1.2 extra items. A separate policy selected people close to a boundary and continued until the remaining unasked items could no longer change either classification. If the observed subtotal is $S$ and $r$ items remain, the possible total lies in $[S,S+3r]$. This policy can leave a decision unchanged or replace it with an arithmetically certain one. For the selected subset, question order was chosen on development data to minimize the number of additional responses.

\begin{table}[htbp]
\centering
\small
\begin{tabular}{lrrr}
\hline
Policy & Mean items & $T\geq5$ & $T\geq10$ \\
 & & FN / FP & FN / FP \\
\hline
Three items and speech & 3.00 & 125 / 228 & 151 / 213 \\
Same inputs, refitted model & 3.00 & 125 / 228 & 156 / 205 \\
Replace Q6 with Q2 & 3.00 & 151 / 210 & 186 / 198 \\
Up to one extra item & 3.52 & 126 / 223 & 152 / 167 \\
Up to two extra items & 4.07 & 95 / 130 & 99 / 135 \\
Selective completion & 3.50 & 90 / 189 & 111 / 151 \\
\hline
\end{tabular}
\caption{Retrospective replay on the same 4,195 DAM participants. Both counts refer to disagreement with the full PHQ-9. FN = false negatives and FP = false positives. At $T\geq5$ the positive and negative denominators were 3,007 and 1,188. At $T\geq10$ they were 1,749 and 2,446. Mean item counts exclude collecting the speech sample.}
\label{tab:dam-policies}
\end{table}

With up to two extra questions, 831 people answered three, 2,235 answered four and 1,129 answered five (Table~\ref{tab:dam-policies}). At $T\geq10$, sensitivity rose from 91.37\% to 94.34\% and specificity from 91.29\% to 94.48\%. The policy corrected 83 previous false negatives and introduced 31, and corrected 102 previous false positives and introduced 24. The net reductions in false-negative and false-positive rates were 2.97 and 3.19 percentage points. Nominal simultaneous 95\% intervals were 1.60--4.35 and 2.21--4.21 points, using 50,000 paired bootstrap draws within the positive and negative groups and a Bonferroni adjustment for the two error contrasts. They condition on the selected items, subgroup, models and thresholds. Among the 152 identical responders, the same change took false negatives from two to one and false positives from 56 to 53. Most of the 57 mild cases in this group still crossed the decision threshold.

Selective completion concentrated the extra burden on 390 people, of whom 231 answered all nine items. It reduced false negatives and false positives at both thresholds with 3.50 items per person overall. Each corrected decision followed from the bounds on the total, assuming a participant would give the same answers under a different order of administration. These comparisons measure the joint effect of collecting more answers and changing the prediction rule. The replay cannot measure response changes, dropout, or the detection of a disorder established by clinical interview.

%% file: budget.tex
\paragraph{A comparison at the same total number of questions.}
After inspecting the adaptive results, we specified a nonadaptive comparison that also used 17,078 item responses. Everyone answered Q4, Q6, Q7 and Q2. Exactly 298 of the 4,195 participants would also answer Q5, chosen uniformly at random. We averaged over all possible assignments, weighting each person's four- and five-item decisions by 0.9290 and 0.0710. Both sets of predictions used the adaptive policy's fitted models, speech score and general-branch cutoffs (0.42 and 0.57), without its special Q1 branch. These cutoffs had been selected for the adaptive policy.

At $T\geq10$, nonadaptive allocation gave an expected 189.0 false negatives and 125.3 false positives, compared with 99 and 135 under adaptive questioning. At the same item budget, the adaptive policy therefore missed about 90 fewer people and produced about 10 more false positives. The adaptive-minus-nonadaptive differences in error rates were $-5.15$ percentage points for false negatives (nominal simultaneous 95\% interval $-6.45$ to $-3.90$) and $+0.40$ for false positives ($-0.39$ to $+1.19$). At $T\geq5$, the expected nonadaptive counts were 163.0 and 144.9, compared with 95 and 130. These paired intervals use the same bootstrap procedure as above and describe expected performance over random allocation. The comparison addresses this choice of items and cutoffs; differences include both the timing and content of follow-up questions.

%% file: mmpsy.tex
\section{Do the same three symptoms help a model read interviews?}
\label{sec:mmpsy}

The DAM analysis identified fatigue or low energy, negative self-appraisal, and difficulty concentrating as candidate symptoms. We carried these concepts into MMPsy, a Chinese-language student interview dataset~\cite{mmpsy}. The text models were fitted within MMPsy. The DAM question scores, decision rules and voice scores were never inputs to these models.

\paragraph{Participants and outcome.}
The public file contains 9,417 answers from 1,275 distinct respondents. Of these respondents, 258 had a PHQ-9 total of at least 10 and 1,017 scored below 10. We used only the respondents' words. We discarded two answers containing explicit scale-related language, split the remaining answers into short passages, and removed duplicate passages within each respondent. This yielded 15,061 passages across respondents. The file supplies a total score for each person but no responses to individual PHQ-9 items. Our outcome was therefore agreement with the total-score cutoff. We could not check whether a passage matched its author's answer to any specific item.

\paragraph{Text representation.}
A frozen Chinese BGE encoder (\texttt{bge-small-zh-v1.5})~\cite{bge} supplied a 512-dimensional unit vector for each passage. The baseline used the normalized mean of those vectors and three log-transformed measures of interview length (number of retained answers, total character count, and length of the longest answer). For each symptom, we wrote three Chinese examples that endorsed it and three that expressed an opposing or temporary experience. For a passage and a symptom, let $p$ and $n$ denote the largest cosine similarities to examples in the two sets. We calculated
\[
e = g\,c\bigl((p-n)/0.20\bigr)\,c\bigl((p-0.55)/0.20\bigr),
\qquad c(x)=\min(1,\max(0,x)).
\]
The context factor $g$ was zero when lexical rules identified denial of the symptom, another person as the subject, or a resolved or past-only experience. Otherwise, missing a current-time expression multiplied $g$ by 0.65 and missing a first-person expression multiplied it by 0.8, starting from 1. A score of zero means that the passage supplied no positive evidence under these rules. The respondent's symptom frequency remains unknown.

For each respondent we retained the largest $e$ for each symptom. A passage attaining this maximum received an increment of twice that value on top of its baseline pooling weight of one. Tied passages shared the increment. When a passage qualified under several symptoms we took the largest increment. We then normalized the weighted mean and appended the three maxima and the same length measures. Keyword and comparison-topic models used the same pooling scheme. The comparison topics were transport, cooking and leisure. A separate model could only add to the baseline log odds through nonnegative coefficients on the three symptom maxima.

\paragraph{Evaluation.}
We used the same five participant folds for all models, stratified by PHQ-9 severity band. For each outer fold we standardized features on the training respondents and fitted an $L_2$-penalized logistic regression ($C=0.02$). Each model's decision threshold maximized balanced accuracy on predictions from three inner folds. For the nonnegative model, the inner-fold baseline logits served as offsets for fitting the three coefficients. We pooled the held-out predictions for AUC, positive-class F1 and counts of false negatives and false positives. The paired DeLong interval for the AUC difference conditions on those predictions and omits variation from refitting.

\begin{table}[htbp]
\centering
\caption{MMPsy results for PHQ-9 $\geq 10$. False negatives (FN) are out of 258 and false positives (FP) out of 1,017. Counts and F1 use thresholds selected within the outer training folds.}
\label{tab:mmpsy}
\begin{tabular}{lrrrr}
\hline
Input or model & AUC & F1 & FN & FP \\
\hline
Three symptom maxima alone & .7446 & .4795 & 83 & 297 \\
Full text and length & .8410 & .5625 & 51 & 271 \\
Full text with symptom weighting & .8414 & .5574 & 54 & 270 \\
Baseline with nonnegative additions & .8410 & .5625 & 51 & 271 \\
Full text with keyword weighting & .8418 & .5760 & 61 & 229 \\
Full text with comparison topics & .8421 & .5616 & 46 & 285 \\
\hline
\end{tabular}
\end{table}

\paragraph{Increment over full text.}
The three maxima alone ranked respondents above chance (Table~\ref{tab:mmpsy}). Adding symptom weighting to full text changed AUC by $+0.00040$ (95\% interval $-0.00190$ to $+0.00270$). Symptom weighting missed three more respondents above the cutoff and flagged one fewer below it. With a common threshold of 0.5, the baseline missed 132 and flagged 70 in error, compared with 130 and 67 after weighting. The direction of the change in missed cases thus depended on the threshold. MMPsy interview questions vary with the respondent's answers, and longer interviews offer more chances to match a symptom. Even the three-maxima model can pick up this difference in opportunity. These estimates describe within-cohort prediction of questionnaire totals. Measuring symptom recognition would require item-level references, and estimating performance elsewhere would require another site.